\documentclass[conference]{IEEEtran}
\IEEEoverridecommandlockouts
\usepackage{cite}
\usepackage{amsmath,amssymb,amsfonts}
\usepackage{algorithmic}
\usepackage{graphicx}
\usepackage{textcomp}
\usepackage{xcolor}
\usepackage{orcidlink}
\usepackage{url}
\def\BibTeX{{\rm B\kern-.05em{\sc i\kern-.025em b}\kern-.08em
    T\kern-.1667em\lower.7ex\hbox{E}\kern-.125emX}}
\begin{document}

\title{A Machine Learning Approach for GHI Bias Correction: Validation of Random Forest Performance Across Sub-Saharan Africa\\
\thanks{This work was supported by FAIR Forward, a GIZ artificial intelligence initiative. Corresponding author: mukiibirogerz@gmail.com.}
}

\author{\IEEEauthorblockN{Rogers Mukiibi \orcidlink{0009-0005-7884-3600}, Andrew Katumba \orcidlink{0000-0001-7699-8426}, Jan Mikelson \orcidlink{0000-0001-5233-4756}, and Christian Nyakairu}
\IEEEauthorblockA{\textit{Marconi Research and Innovation Lab} \\
\textit{Department of Electrical and Electronics} \\
\textit{Makerere University,}
Kampala, Uganda \\
rogers.mukiibi@students.mak.ac.ug, andrew.katumba@mak.ac.ug, \\
jan.mikelson@mak.ac.ug, nyakairu.christian@students.mak.ac.ug}
}

\makeatletter
\def\@IEEEaftertitletext{\vspace{-2em}}
\makeatother

\maketitle

\begin{abstract}
Sub-Saharan Africa (SSA) offers high potential for solar energy, but the scarcity of ground measurements of Global Horizontal Irradiance (GHI) results in an over-reliance on satellite-based GHI estimates. Such estimates have been shown to contain substantial bias, which significantly compromises PV project bankability.

To address this challenge, we introduce a machine learning framework for GHI bias correction. The method uses a Random Forest model trained on ground measurements from 21 African sites. By integrating multi-scale satellite GHI estimates (NASA CERES, CAMS) alongside atmospheric and topographical variables (MERRA-2) as input features, the model directly predicts local GHI, effectively overriding the systematic biases of the raw satellite data.

Validated on an independent network of 53 Ugandan stations, the bias-corrected GHI substantially outperforms uncorrected products. The model achieved an RMSE of 0.582 $kWhm^{-2}d^{-1}$, compared with 0.713 $kWhm^{-2}d^{-1}$ (NASA CERES), representing an 18.4\% error reduction. These results confirm that machine learning correction strengthens the reliability of satellite-based solar resource assessments in data-scarce regions.
\end{abstract}

\begin{IEEEkeywords}
Sub-Saharan Africa, solar resource assessment, GHI estimation, satellite bias correction, Random Forest, CAMS, NASA CERES, reanalysis data, machine learning
\end{IEEEkeywords}

\section{Introduction}\label{sec:Intro}
Africa is considered to have some of the highest potential for PV systems, with 60\% of the world's best solar resource \cite{santos2023overview}. 
East Africa receives a significant share of this solar resource with Uganda's average solar potential standing at 4.6 $kWhm^{-2}d^{-1}$ \cite{katongole2023spatial}. 
Similarly, 70\% of regions in Kenya receive approximately 5.0 $kWhm^{-2}d^{-1}$ \cite{oloo2015spatial}, while Rwanda's average minimum is at 4.3 $kWhm^{-2}d^{-1}$ \cite{museruka2007assessment}. These values place substantial parts of Sub-Saharan East Africa within a “medium-to-high” irradiance band defined in a recent PV-performance analysis \cite{elazab2025comparative} which supports solar photovoltaic (PV) developments with minimal seasonal impacts. Despite this potential, the deployment of PV systems is hindered by significant uncertainty in resource assessment \cite{gichia2021measuring}. The primary barrier is the scarcity of high-quality, long-term ground-based measurements \cite{palmer2021evaluation}.

Solar resource estimation in East Africa has been attempted using interpolation methods or simple empirical models \cite{mubiru2007interpolating, mubiru2008estimation}. Consequently, modern developers rely heavily on satellite-derived datasets such as NASA’s Clouds and the Earth's Radiant Energy System (NASA CERES) and the Copernicus Atmosphere Monitoring Service (CAMS) \cite{sawadogo2023hourly, amillo2018comparison, katongole2024empowering}.

However, these satellite-based estimates have been shown to contain substantial bias for East and West Africa \cite{uwanyirigira2025assessment}. For instance, Sawadogo et al. \cite{sawadogo2023hourly} reported normalized Root Mean Square Errors (nRMSE) exceeding 30\% in all-sky GHI for CAMS, SARAH-2, ERA4 and MERRA-2 in West Africa. Similarly, Amillo et al. \cite{amillo2018comparison} and Palmer and Blanchard \cite{palmer2021evaluation} also support Sawadogo et al. in showing that while satellite products like CAMS generally outperform reanalysis datasets (e.g., MERRA-2) in capturing cloud modulation, they still suffer from systematic errors due to aerosol uncertainty and cloud-detection limitations in tropical zones.

Bias correction in GHI estimates for Sub-Saharan Africa has recently gained attention in work such as Adigun et al. \cite{adigun2025physics}. In that work, the authors employed a sophisticated physics-constrained deep-learning framework (PhysConDL) that integrates radiative transfer principles into neural networks to correct systematic biases in solar radiation data across Africa. Their results show that deep learning can reduce mean absolute errors (MAE) by 70--85\% continent-wide and improve correlation coefficients from below 0.90 to exceeding 0.97. Crucially, they identify that uncorrected models often overestimate radiation by 0.75--1.4 $W/m^2$, with much larger discrepancies exceeding 20 $W/m^2$ in equatorial regions, a finding that strongly corroborates the regional bias patterns observed in our study.

This study builds upon this transition toward machine learning by presenting a bias correction framework optimized for scalability and simplicity in data-scarce regions. While recent complex deep learning architectures \cite{adigun2025physics} have proven the efficacy of learning GHI error functions from atmospheric states, our work aligns with this robust strategy using a simpler Random Forest model. We employ this lightweight approach, combining standard atmospheric data (from reanalysis and satellite sources) as input features to directly predict local GHI, thereby resolving the systematic biases inherent in NASA CERES and CAMS operational products. By training on 21 diverse African sites and validating on 53 independent Ugandan locations, we demonstrate a low-resource method to regionalize effectively global satellite products for local energy applications, avoiding the need for the dense training data typically required by direct prediction models built from scratch.

\section{Data}\label{sec:Data}

\subsection{Target variable}
The primary target in the training data was daily global horizontal irradiation (GHI), collected from 23 sites across Africa, as summarized in Table~\ref{tab:ground_data}. Eighteen sites were provided by CrossBoundary Energy, while five additional Ugandan sites were sourced from the Ministry of Energy and Mineral Development (MEMD) and Makerere University's Physics Department. 

The data were cleaned first by visual inspection (removing obviously incorrect GHI values). Upper bound outliers (e.g., values exceeding a theoretical maximum of 12 $kWhm^{-2}d^{-1}$) were identified and removed. Lower bound outliers, identified using interquartile range analysis, were also dropped to reduce noise. After dropping outliers, gaps in data were handled on a yearly resolution, with years that had more than 5\% of the data missing excluded in the dataset. For years with gaps smaller than 5\% the data was imputed using k-nearest neighbors (k-NN). 

\begin{table}[!ht]
\centering
\caption{Summary of ground-based solar irradiation data sources by country, site, and collection period.}
\begin{tabular}{lll}
    \textbf{Country}    & \textbf{Sites}            & \textbf{Duration} \\
    Egypt               & 1 Site                    & 2023 to 2024      \\
    Ghana               & 3 Sites                   & 2019 to 2024      \\
    Kenya               & 11 Sites                  & 2020 to 2024      \\
    Madagascar          & 2 Sites                   & 2023 to 2024      \\
    Nigeria             & 2 Sites                   & 2020 to 2024      \\
    Uganda              & 5 Sites                   & 2020 to 2021      \\
\end{tabular}
    \label{tab:ground_data}
\end{table}

The validation dataset utilized 56 TransAfrican Hydro-Meteorological Observatory (TAHMO) stations compiled by Katongole et al. \cite{katongole2023spatial}. Equipped with ATMOS 41 sensors, these stations have a factory-specified GHI uncertainty of $\pm5\%$. Three overlapping locations were excluded, leaving 53 independent validation sites. Although the original dataset spanned 2015 to 2022, the evaluation period was restricted to 2017 to 2022 to eliminate early records with missing values in the satellite variables. The ground data were only available at a monthly temporal resolution, a standard commonly used in Solar PV project financing \cite{oloya2021techno, ebhota2023assessment}. To match this, predictors needed by the model were queried from open-source datasets at a daily resolution to generate daily predictions of GHI for all days between 2017 and 2022. These daily predictions were arithmetically averaged within each calendar month, and the resulting monthly aggregates were compared against both the uncalibrated and calibrated ground measurements, as well as the baseline estimates from NASA CERES and CAMS.

\begin{figure}[!ht]
    \centering
    \includegraphics[width=1\linewidth]{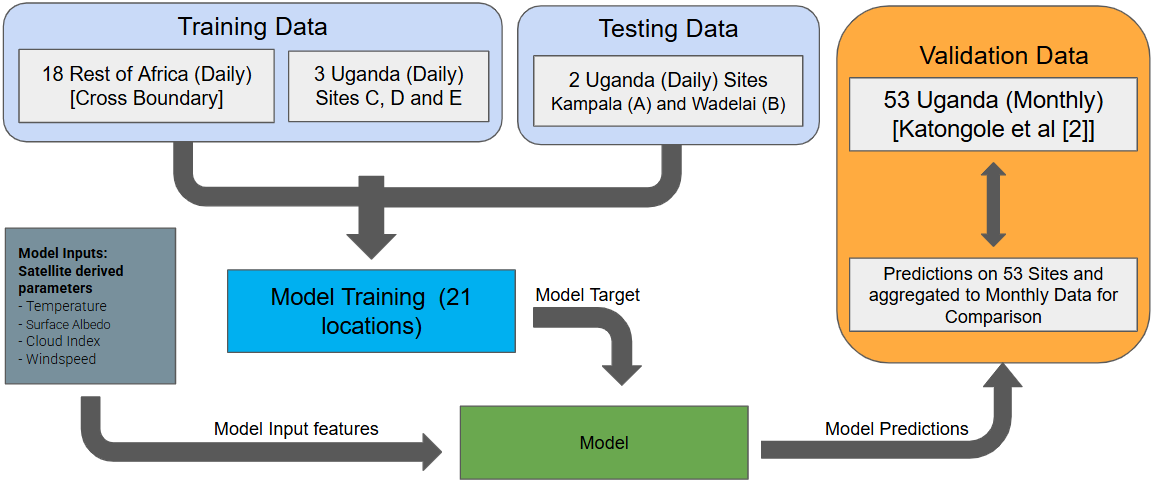}
    \caption{Workflow showing the data sources, training–validation split, and model pipeline for bias correction.}
    \label{fig:workflow}
\end{figure}

\subsection{Predictor variables}
The model took 33 variables as input, sourced mainly from open-source satellite and reanalysis datasets; a full list of these predictors is provided in Table~\ref{tab:predictor_description}. The majority of predictors are accessed through the data services of NASA Power and CAMS \cite{timecopernicus}, accessible through the Python \texttt{iotools} library of \texttt{pvlib} \cite{jensen2023pvlib}. 

\begin{table*}[!ht]
    \centering
    \caption{Description of meteorological, radiative, surface and derived 
    predictors used in the study.}
    \begin{tabular}{llll}
    \textbf{predictor Name}  & \textbf{Category} & \textbf{Source}              & \textbf{Description}                                \\
    ALLSKY\_SFC\_SW\_DWN     & Radiation         & CERES SYN1deg                & All-sky surface downward shortwave irradiance (GHI) \\
    ALLSKY\_SFC\_SW\_DIFF    & Radiation         & CERES SYN1deg                & All-sky surface shortwave diffuse irradiance (DHI)  \\
    ALLSKY\_SFC\_SW\_DNI     & Radiation         & CERES SYN1deg                & All-sky surface shortwave direct normal irradiance  \\
    CLRSKY\_SFC\_LW\_DWN     & Radiation         & CERES SYN1deg                & Clear-sky surface downward longwave irradiance      \\
    AOD\_55\_ADJ             & Radiation         & CERES SYN1deg                & Aerosol optical depth at 550 nm (adjusted)          \\
    CLOUD\_AMT               & Radiation         & CERES SYN1deg                & Cloud amount                                        \\
    PW                       & Meteorology       & CERES SYN1deg                & Precipitable water                                  \\
    AIRMASS                  & Radiation         & CERES SYN1deg                & Air mass                                            \\
    DISPH                    & Radiation         & CERES SYN1deg                & Zero-plane displacement height                      \\
    SRF\_ALB\_ADJ            & Radiation         & CERES SYN1deg                & Surface albedo (adjusted)                           \\
    ALLSKY\_KT               & Radiation         & CERES SYN1deg                & All-sky insolation clearness index                  \\
    T2M                      & Meteorology       & GMAO MERRA-2                 & Dry bulb temperature at 2 metres                    \\
    RH2M                     & Meteorology       & GMAO MERRA-2                 & Relative humidity at 2 metres                       \\
    PS                       & Meteorology       & GMAO MERRA-2                 & Surface pressure                                    \\
    WS2M                     & Meteorology       & GMAO MERRA-2                 & Wind speed at 2 metres                              \\
    T2M\_RANGE               & Meteorology       & GMAO MERRA-2                 & Temperature range at 2 metres                       \\
    PRECTOTCORR              & Meteorology       & GMAO MERRA-2                 & Corrected total precipitation                       \\
    Z0M                      & Meteorology       & GMAO MERRA-2                 & Surface roughness                                   \\
    V2M                      & Meteorology       & GMAO MERRA-2                 & Northward wind component at 2 metres                \\
    PBLTOP                   & Meteorology       & GMAO MERRA-2                 & Planetary boundary layer top pressure               \\
    TO3                      & Meteorology       & GMAO MERRA-2                 & Total column ozone                                  \\
    RHOA                     & Meteorology       & GMAO MERRA-2                 & Surface air density                                 \\
    GWETTOP                  & Meteorology       & GMAO MERRA-2                 & Surface soil wetness                                \\
    ghi\_clear\_cams         & Radiation         & CAMS radiation service       & Global horizontal clear-sky irradiation             \\
    dhi\_clear\_cams         & Radiation         & CAMS radiation service       & Diffuse horizontal clear-sky irradiation            \\
    dni\_clear\_cams         & Radiation         & CAMS radiation service       & Direct normal clear-sky irradiation                 \\
    ghi\_cams                & Radiation         & CAMS radiation service       & Global horizontal all-sky irradiation               \\
    dhi\_cams                & Radiation         & CAMS radiation service       & Diffuse horizontal all-sky irradiation              \\
    dni\_cams                & Radiation         & CAMS radiation service       & Direct normal all-sky irradiation                   \\
    kt\_cams                 & Derived           & Derived from CAMS            & CAMS clear-sky attenuation ratio (clear/all-sky)    \\
    dayofyear\_sin           & Temporal          & Derived from timestamp       & Sine encoding of day of year                        \\
    dayofyear\_cos           & Temporal          & Derived from timestamp       & Cosine encoding of day of year                      \\
    altitude                 & Terrain           & Computed (pvlib)             & Elevation above sea level                           \\
    \end{tabular}
    \label{tab:predictor_description}
\end{table*}

Through NASA Power, surface and atmospheric radiative fluxes, as well as cloud and aerosol predictors, were obtained from the \textbf{NASA CERES SYN1deg} dataset (Edition 4A); a global, gridded product combining NASA CERES broadband flux measurements with geostationary-satellite, MODIS observations and aerosol data \cite{rutan2015ceres, su2005deriving, doelling2016advances}. 
Meteorological variables (like 2 m temperature, surface pressure, 2 m wind, total precipitable water, precipitation, surface flux diagnostics) were retrieved from Modern-Era Retrospective analysis for Research and Applications, Version 2 (MERRA-2) reanalysis \cite{gelaro2017modern}, specifically using the inst1\_2d\_asm\_Nx, tavg1\_2d\_flx\_Nx, and statD\_2d\_slv\_Nx file collections distributed by the NASA Goddard Earth Sciences Data and Information Services Center (GES-DISC) \cite{MERRA2_inst1_2d_asm_Nx, MERRA2_tavg1_2d_flx_Nx}. 

Additional irradiance variables, both all-sky and clear-sky global, direct, and diffuse components, were obtained from CAMS solar radiation products based on the Heliosat-4 \cite{qu2017fast} approach using the McClear and McCloud algorithms \cite{gschwind2019improving}. From these, we derived a clearness index (kt\_cams) as the ratio of clear-sky GHI to all-sky GHI, which was included among the predictors.

Sinusoidal encodings of day-of-year (sine and cosine) were included to 
capture seasonal and solar-geometric variability, alongside site altitude 
as a terrain descriptor. These extend the predictor set to capture seasonal, diurnal, and location-dependent variability.

\section{Methodology}\label{sec:Methods}
The model used to predict daily global horizontal irradiance (GHI) is a \texttt{RandomForestRegressor} configured using grid search. The optimal hyperparameters were found to be 300 trees, a minimum leaf size of 2, and a maximum features fraction of 0.5, and with a fixed seed of 42. Different machine learning algorithms were tested and individually optimized via grid search, ranging from Linear and Ridge Regressors to SVR and XGBoost. The Random Forest provided better results compared to XGBoost and captured the nonlinear behavior of GHI in the validation set more effectively. A detailed discussion of the model comparisons is provided in Section \ref{sec:ModelSelection}. The final choice of the Random Forest model was based on its superior daily-scale performance on the held-out test set and its inherent ability to capture complex atmospheric dynamics better than simpler linear approaches. The comparative performance is detailed in Section \ref{Sec:Validation}.

The Random Forest Regressor was trained using 33 predictors derived from satellite reanalyses and geospatial data. The training dataset comprised daily records from 21 spatially distinct sites (18 CrossBoundary Energy sites across SSA plus 3 Ugandan sites). The held-out test set contained daily records from 2 Ugandan sites; Kampala and Wadelai, ensuring spatial independence between training and evaluation. This split strategy maintains geographic separation while providing sufficient test data for robust performance estimation.

\section{Results and Discussion}\label{sec:Results}
\subsection{Daily-Scale Performance and Model Selection Justification}\label{sec:ModelSelection}

To address potential concerns regarding model complexity and the inability to assess daily accuracy on the independent monthly validation set, we present the daily performance of the candidate models on the held-out test set (Sites A and B, n=1,120 daily records). As shown in Table~\ref{tab:dailymetrics}, the non-linear ensemble models (Random Forest and XGBoost) significantly outperform the linear models (Linear and Ridge Regression).

\begin{table}[!ht]
    \centering
    \caption{Daily performance of candidate models and satellite baselines on held-out test sites. Errors in $kWhm^{-2}d^{-1}$.}
    \label{tab:dailymetrics}
    \begin{tabular}{lcccc}
        \textbf{Model / Product}  & \textbf{RMSE} & \textbf{MAE} & \textbf{R$^2$}   & \textbf{MBE}  \\
        \hline
        \multicolumn{4}{c}{\textit{Machine learning models}}                                        \\
        \hline
        Random Forest             & 0.446         & 0.339        & 0.883            & -0.053        \\
        XGBoost Regressor         & 0.464         & 0.355        & 0.874            & 0.007         \\
        SVR Model                 & 0.507         & 0.393        & 0.849            & 0.069         \\
        Linear Regression         & 0.829         & 0.704        & 0.596            & -0.361        \\
        Ridge Regression          & 0.829         & 0.704        & 0.597            & -0.360        \\
        \hline
        \multicolumn{4}{c}{\textit{Satellite baselines}}                                            \\
        \hline
        NASA CERES                & 0.761         & 0.578        & 0.660            & 0.218         \\
        CAMS                      & 0.540         & 0.417        & 0.829            & 0.348         \\
    \end{tabular}
\end{table}

The Random Forest model achieved the lowest RMSE (0.446~$kWhm^{-2}d^{-1}$) and highest $R^2$ (0.883) on the held-out test set, marginally outperforming XGBoost and substantially beating the linear models. For reference, evaluating the uncorrected satellite products (NASA CERES: RMSE = 0.761, CAMS: RMSE = 0.540~$kWhm^{-2}d^{-1}$) on the same held-out sites confirms that the ensemble machine learning models dramatically reduce daily prediction error. This result justifies the use of a non-linear approach to resolve complex, localized atmospheric biases. While the primary validation remains the monthly aggregated results against the 53 sites (Sections \ref{Sec:Validation} and \ref{sec:Discussion}), these daily metrics confirm the model's robustness at the fundamental daily temporal resolution.

\subsection{Validation on Independent Ugandan Network}\label{Sec:Validation}

Following daily-scale model training and testing, an independent validation was performed using 2015–2022 monthly aggregates from the Ugandan TAHMO stations. The training dataset relies on thermopile pyranometers, whereas the validation network uses ATMOS 41 silicon sensors \cite{katongole2023spatial}. To resolve the resulting cross-network calibration drift, a co-located sensor analysis was conducted for Makerere University site data ($0.333542^\circ\text{ N}, 32.56863^\circ\text{ E}$). This revealed a systematic under-reporting by the validation sensor, yielding a linear rescaling factor of 1.180 which was applied across the validation data. While scaling an entire national network based on a single co-located site introduces spatial uncertainty, it is a necessary compromise to harmonize differing sensor technologies. To ensure transparency and demonstrate that model efficacy is not an artifact of this calibration, predictive accuracy was evaluated against both the raw (uncalibrated) and calibrated validation data (Table \ref{tab:overall_metrics}).

Predictive accuracy against this calibrated ground network was systematically evaluated using Mean Absolute Error (MAE), Root Mean Square Error (RMSE), their normalized variants (nMAE and nRMSE), Mean Bias Error (MBE), the Coefficient of Determination ($R^2$), and the Index of Agreement (IOA).

\begin{table}[!ht]
    \centering
    \caption{Metrics for 53 Validation Sites (Uncalibrated vs. Calibrated). Errors in $kWhm^{-2}d^{-1}$.}
    \label{tab:overall_metrics}
    \resizebox{\linewidth}{!}{%
    \begin{tabular}{l|ccc|ccc}
        & \multicolumn{3}{c|}{\textbf{Uncalibrated Data}}   & \multicolumn{3}{c}{\textbf{Calibrated Data}}                          \\
        \textbf{Metrics}    & \textbf{NASA} & \textbf{CAMS} & \textbf{RF Model} & \textbf{NASA} & \textbf{CAMS} & \textbf{RF Model} \\
        \hline
        RMSE                & 1.229         & 1.308         & 0.871             & 0.713         & 0.725         & 0.582             \\
        nRMSE (\%)          & 28.89         & 30.74         & 20.47             & 14.20         & 14.43         & 11.58             \\
        MAE                 & 1.115         & 1.218         & 0.746             & 0.515         & 0.542         & 0.420             \\
        nMAE (\%)           & 26.20         & 28.64         & 17.54             & 10.25         & 10.80         & 8.36              \\
        MBE                 & 1.099         & 1.210         & 0.717             & 0.333         & 0.444         & -0.050            \\
        R$^2$               & -3.521        & -4.118        & -1.270            & -0.092        & -0.128        & 0.273             \\
        IOA                 & 0.453         & 0.455         & 0.550             & 0.597         & 0.639         & 0.653             \\
    \end{tabular}%
    }
\end{table}

As Table \ref{tab:overall_metrics} demonstrates, the Random Forest (RF) Model significantly outperforms the baseline satellite products in both scenarios. Against the uncalibrated ground data, the raw satellite products exhibit greater positive biases (MBE $> 1.0$). Yet, the Random Forest model maintains a substantially lower RMSE of 0.871 $kWhm^{-2}d^{-1}$ than NASA (1.229) and CAMS (1.308), proving it captures regional attenuation dynamics rather than merely memorizing a static offset. 

When the calibration factor is applied, absolute errors drop across all datasets, but the Random Forest model maintains its lead with a final RMSE of 0.582 $kWhm^{-2}d^{-1}$, compared to 0.713 for NASA CERES (an 18.4\% error reduction). The model's MBE of $-0.050$ reflects a negligible bias, whereas both satellite products continue to systematically overestimate. Furthermore, the Random Forest model achieves a positive $R^2$ (0.273) and the highest IOA (0.653), confirming that its bias correction successfully tracks the underlying physical signal better than raw satellite estimates. 

\subsection{Discussion: Spatial and Temporal Variation in Solar Resource Patterns}\label{sec:Discussion}

\begin{figure*}[!ht]
    \centering
    \includegraphics[width=0.94\linewidth]{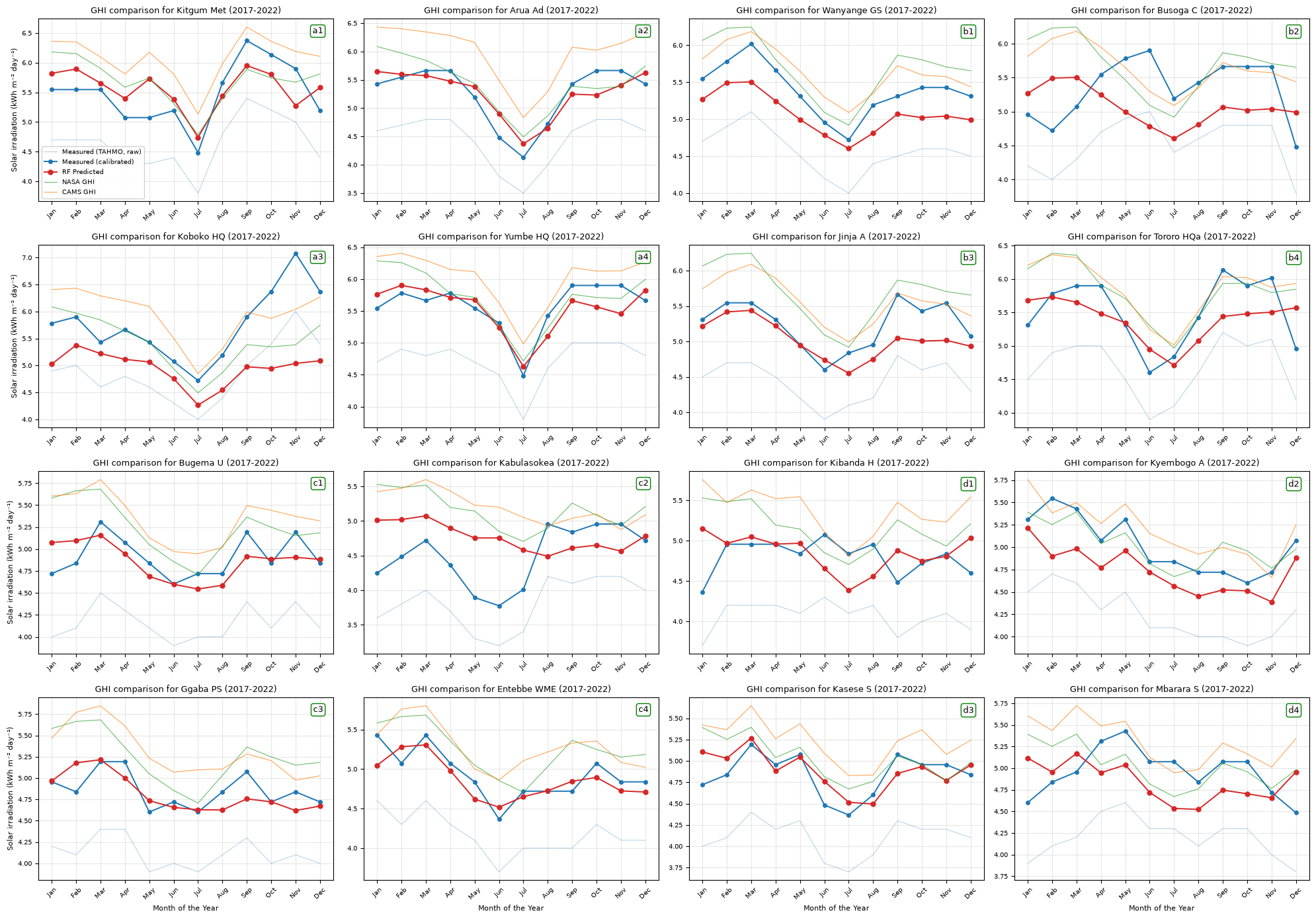}   
    \caption{Monthly comparison of Calibrated Measured (solid dark blue), Raw Measured (light blue dotted), Predicted (red), NASA (green), and CAMS (orange) GHI. (a) Northern Region (b) Eastern Region (c) Central Region (d) Western Region}
    \label{fig:monthly_results}
\end{figure*}

The regional comparison across 16 representative stations (Figure \ref{fig:monthly_results}) highlights both the high microclimatic volatility of the Ugandan solar resource and a key structural limitation of the machine learning framework: its tendency to rely heavily on the phase trajectories of its satellite predictors when the ground truth exhibits sharp, localized variance.

\textbf{Northern Region (a):}
Stations such as Kitgum Met (a1), Yumbe HQ (a4) and Arua Ad (a2) exhibit a pronounced unimodal seasonal amplitude, characterized by a sharp irradiance drop in July and August during the primary regional wet season. While the Random Forest model successfully dampens this systematic positive satellite envelope, it exhibits a severe oversmoothing effect at Koboko HQ (a3), completely failing to capture the late-year microclimatic surge where measured GHI sharply peaks near 7.0 $kWhm^{-2}d^{-1}$.

\textbf{Eastern Region (b):}
This zone displays complex, lake-induced variations that are poorly captured by global datasets. Raw satellite baselines run consistently high throughout the year. The Random Forest model succeeds in shifting the overpredicted satellite signal down to a realistic baseline, but it systematically underpredicts the true calibrated GHI at Wanyange GS (b1) and Busoga C (b2). Furthermore, at Busoga C (b2), the Random Forest model fails to track the phase trajectory of the ground data, smoothing through localized seasonal transitions and demonstrating that coarse reanalysis predictors cannot fully resolve local lake microclimates.

\textbf{Central Region (c):}
Due to persistent convective cloud cover from Lake Victoria and urban aerosol loading, Central sites record the lowest absolute irradiance profiles (spanning 3.5 to 5.0 $kWhm^{-2}d^{-1}$). NASA CERES and CAMS systematically overpredict here, completely missing local cloud dynamics. The Random Forest model demonstrates its most reliable alignment in this zone by suppressing this massive positive bias to match the lower true mean. However, it still operates primarily as a smoothed seasonal estimator. When the true ground data experiences sharp monthly changes, such as the brief mid-year drops seen at Kabulasokea (c2) and Bugema U (c1), the Random Forest model follows the trend lines of the satellite data.

\textbf{Western Region (d):}
This region exhibits a bimodal pattern characteristic of the equatorial crossing with irradiance peaks in March and September. Satellite baselines treat this region with a relatively flat overestimation offset. The Random Forest model successfully corrects the mean absolute magnitude but actively compresses the true seasonal amplitude. It routinely underpredicts the high dry-season peaks at Kibanda H (d1) and Kyembogo A (d2). 

In summary, the Random Forest model successfully resolves the macro-scale positive bias of global satellite products, rendering them viable for baseline planning. However, this correction suffers from a loss of localized variance; during periods of high ground-truth volatility, the model lacks the independent predictive capacity to diverge from its inputs and defaults to tracking the smooth temporal trajectories of the raw satellite datasets.

\subsection{Feature Importance and Physical Interpretation}

\begin{figure}[!ht]
\centering
\includegraphics[width=0.9\linewidth]{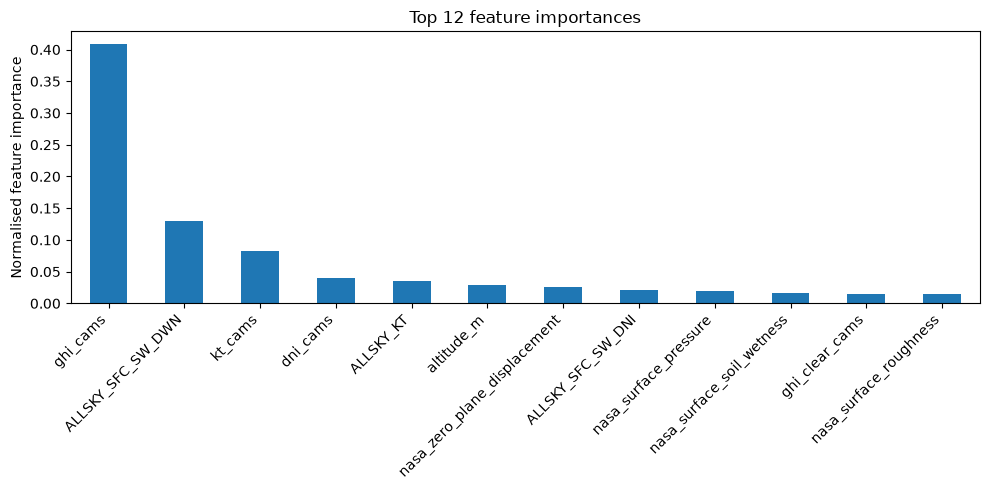}
\caption{Top 12 feature importances for the Random Forest model.}
\label{fig:featimp}
\end{figure}

Normalized feature importances (Figure \ref{fig:featimp}) reveal the physical drivers of satellite bias. The CAMS estimated GHI (ghi\_cams) provides the dominant base signal at 41 percent. However, utilizing NASA CERES (ALLSKY\_SFC\_SW\_DWN) for an additional 13 percent allows the model to build an algorithm consensus, offsetting the individual blind spots of each satellite.

Secondary features explain where these satellites struggle most. The clear-sky index (kt\_cams) highlights that estimation errors scale dynamically with local cloud attenuation. Finally, surface predictors like altitude, soil wetness, and roughness empower the model to correct for topographic and microclimatic effects, such as lake-driven convection, which coarse satellite grids routinely miss.

\section{Conclusion}\label{sec:Conclusion}

The primary aim of this study was to address the persistent issue of high bias in satellite-derived GHI estimates over Sub-Saharan Africa by introducing a machine learning bias correction framework. We successfully demonstrated that a Random Forest model, trained to learn systematic deviations between existing satellite products (CAMS, NASA CERES) and sparse ground measurements, yields a bias-corrected GHI that is more accurate and reliable for solar resource assessment. The model achieved this by leveraging the physical richness of satellite GHI and meteorological predictors, primarily using ghi\_cams to generate its final correction. The model is deployed as a web tool available on request, and the source code is publicly available at \url{https://github.com/Marconi-Lab/SolarIrradiation}.

The validation against an independent network of 53 Ugandan stations provided strong quantitative evidence of the framework's efficacy. The corrected product achieved an RMSE of $\mathbf{0.582}$ $kWhm^{-2}d^{-1}$, representing an $\mathbf{18.4\%}$ reduction in error compared to the NASA CERES baseline (0.713 $kWhm^{-2}d^{-1}$).

In summary, this work shows that integrating machine learning with existing satellite datasets is a powerful strategy to overcome data scarcity and bias in solar resource assessment. The bias-corrected product’s superior performance, as reflected by its substantially reduced errors and highest IOA, directly translates to enhanced reliability and bankability for PV projects in Africa. This framework offers a scalable solution to improve the accuracy of solar energy planning across other data-scarce regions.

\section{Acknowledgment}
This work was carried out at the Marconi Research and Innovation Lab, Makerere University, under a grant from GIZ through FAIR Forward, on behalf of the German Federal Ministry for Economic Cooperation and Development (BMZ). We thank the team at the Marconi Research and Innovation Lab.

We thank the Ministry of Energy and Mineral Development (MEMD) in Uganda, Makerere University's Physics Department and CrossBoundary Energy for providing ground-measured solar irradiation data and their support.

The satellite and reanalysis data used in this work were obtained from publicly available data services. Surface and atmospheric radiative fluxes, aerosol and cloud predictors were sourced from the CERES SYN1deg (Edition 4A) dataset distributed by NASA Langley Research Center / NASA GES DISC, while meteorological and land-surface variables were retrieved from MERRA-2 via NASA GES DISC, both under NASA’s open-data program.

We also acknowledge the use of solar-irradiance data from the Copernicus Atmosphere Monitoring Service (CAMS) Radiation Service, accessed through the Atmosphere Data Store (ADS).

\bibliographystyle{IEEEtran}
\bibliography{bibliography} 

\end{document}